\documentclass[letterpaper]{article} 
\usepackage[preprint]{aaai2027}  
\usepackage{times}  
\usepackage{helvet}  
\usepackage{courier}  
\usepackage[hyphens]{url}  
\usepackage{graphicx} 
\usepackage{natbib}  
\usepackage{caption} 
\usepackage{algorithm}
\usepackage{algorithmic}
\usepackage{amsmath}
\usepackage{amssymb}
\usepackage{booktabs}
\usepackage{multirow}
\usepackage{newfloat}
\usepackage{listings}
\DeclareCaptionStyle{ruled}{labelfont=normalfont,labelsep=colon,strut=off} 
\floatstyle{ruled}
\newfloat{listing}{tb}{lst}{}
\floatname{listing}{Listing}
\title{Bridging the Reachability-Completion Gap in Active UAV Vision-Language Navigation: A Benchmark and Framework}
\author{
    Lin Zhao\textsuperscript{\rm 1},
    Xiangxian Li\textsuperscript{\rm 1,\rm 2}\thanks{Corresponding author},
    Yang Gu\textsuperscript{\rm 1},
    Anran Lu\textsuperscript{\rm 1},
    Yawen Zheng\textsuperscript{\rm 3},\\
    Haiyan Li\textsuperscript{\rm 4},
    Juan Liu\textsuperscript{\rm 1,\rm 2},
    Yulong Bian\textsuperscript{\rm 1,\rm 2},
    Di Huang\textsuperscript{\rm 5,\rm 6}
}
\affiliations{
    \textsuperscript{\rm 1}School of Airspace Science and Engineering, Shandong University\\
    \textsuperscript{\rm 2}Shandong Key Laboratory of Intelligent Electronic Packaging Testing and Application, Shandong University\\
    \textsuperscript{\rm 3}Institute of Software Chinese Academy of Sciences\\
    \textsuperscript{\rm 4}School of Information Science and Engineering, Yunnan University\\
    \textsuperscript{\rm 5}State Key Laboratory of Complex and Critical Software Environment, Beihang University\\
    \textsuperscript{\rm 6}School of Computer Science and Engineering, Beihang University\\
    \{zhaokfn, 202400810044, luanran\}@mail.sdu.edu.cn,
    \{xiangxianli, zzzliujuan, bianyulong\}@sdu.edu.cn,\\
    zhengyawen@iscas.ac.cn,
    leehy@ynu.edu.cn,
    dhuang@buaa.edu.cn
}

\begin{document}
\maketitle
\begin{abstract}
Vision-Language Navigation (VLN) is progressing toward instruction-driven UAV agents for autonomous inspection. Prevailing benchmarks focus on destination arrival, neglecting whether agents acquire task-valid visual evidence after arrival. We formalize this discrepancy as the \emph{reachability-completion gap}, wherein navigation success does not entail embodied completion. To study this gap, we introduce \textbf{AirInspect}, a benchmark built on the Landmark--Target--Evidence (L--T--E) protocol that separately evaluates semantic navigation, viewpoint refinement, and evidence acquisition. We further present \textbf{ActUAV}, a hierarchical active-perception method that decouples long-range semantic navigation from near-field optimization via event-triggered recovery and deterministic geometric gating. Experiments in simulation show that ActUAV outperforms tested baselines, while AirInspect exposes post-arrival evidence failures—especially in fine-grained inspection—obscured by navigation-centric metrics. These findings underscore the necessity of evaluating embodied visual completion beyond mere arrival.
\end{abstract}
\begin{links}
    \link{Project}{https://github.com/ZK1346/ActUAV-AirInspect}
\end{links}

\section{Introduction}
\label{sec:intro}
Vision-Language Navigation (VLN) is evolving from constrained indoor settings toward instruction-driven embodied UAV agents~\cite{shakhatreh2019unmanned,nex2022uav} for autonomous inspection, infrastructure monitoring, and disaster response~\cite{park2023visual,zhang2025citynavagent,wang2025towards,li2022virtual}. Recent advances in foundation models have improved semantic reasoning and language-conditioned control in embodied systems~\cite{hu2025llvm,ahn2022saycan,zitkovich2023rt,uavflow2025}. However, UAV inspection demands more than arrival, requiring active viewpoint optimization to acquire task-valid evidence. Consequently, navigation success is an intermediate milestone rather than the objective.

\begin{figure}[t]
\centering
\includegraphics[width=\columnwidth]{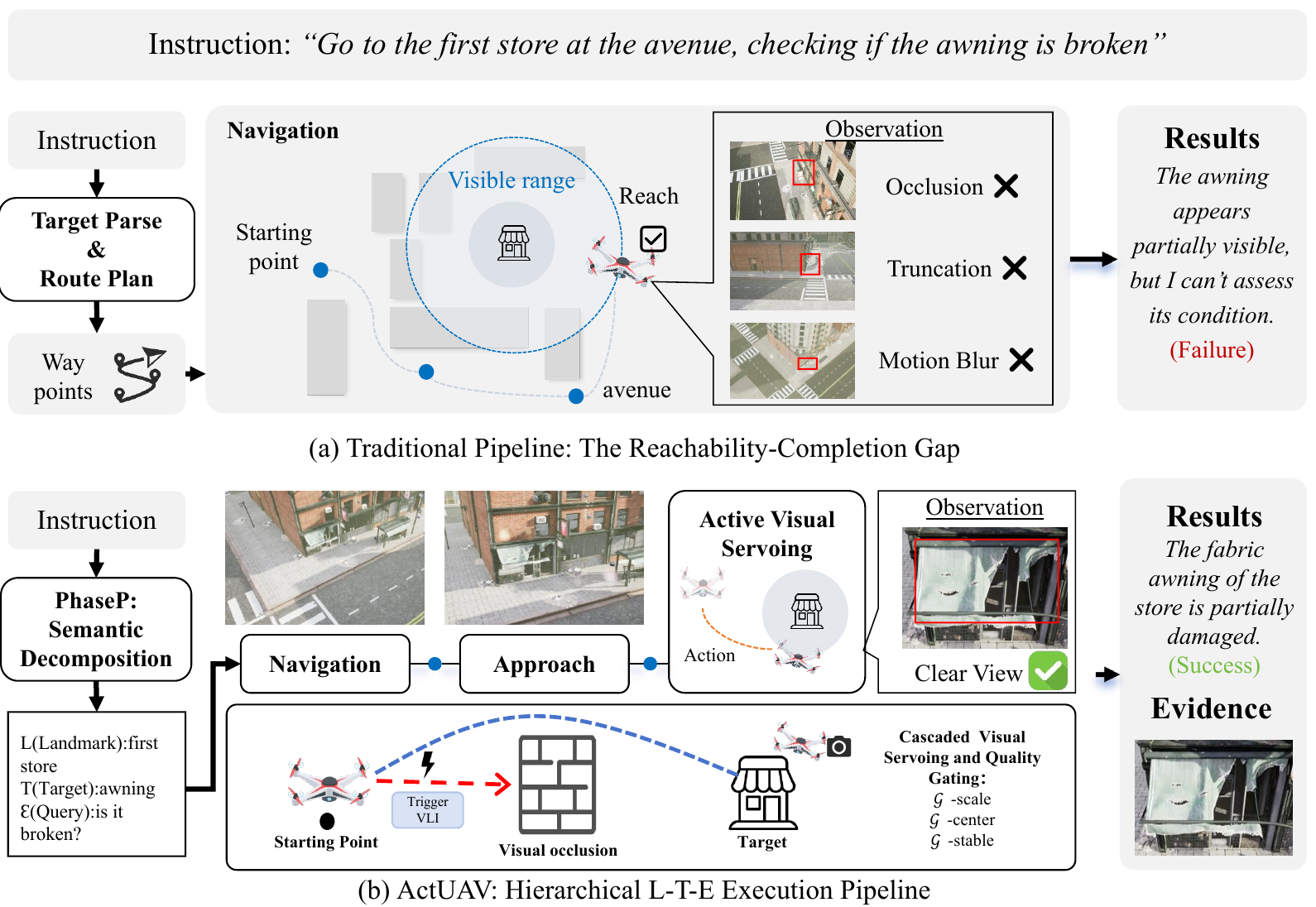}
\caption{The reachability-completion gap. (a) UAV-VLN agent halts near the target with poor evidence quality. (b) ActUAV bridges this gap via active viewpoint optimization.}
\label{fig:Teaser}
\end{figure}

Existing UAV-VLN systems primarily optimize semantic routing toward target regions~\cite{liu2023aerialvln,fan2023aerial,song2025towards,xiao2025uav,gao2025openfly,wang2025airstar}, and are commonly evaluated by navigation success or coarse field-of-view coverage~\cite{wang2025towards,xiao2025uav,gao2025openfly}. Such metrics implicitly assume that successful arrival implies successful inspection. However, this assumption breaks down in complex urban environments, where occlusion, viewpoint quality, and image scale frequently prevent reliable evidence acquisition despite successful navigation. 

This paper terms this discrepancy the \emph{reachability-completion gap}.
Bridging this gap necessitates active perception and continuous viewpoint refinement rooted in visual servoing \cite{chaumette2006visual,gans2007stable} and active vision~\cite{bajcsy2018revisiting,keipour2022visual,falanga2017vision}. Current platforms such as UAV-ON~\cite{xiao2025uav}, OpenFly~\cite{gao2025openfly}, AerialVLN~\cite{liu2023aerialvln}, and OpenUAV~\cite{wang2025towards} evaluate destination arrival, offering limited capacity to disentangle navigation failures from terminal evidence acquisition.
To address this, we introduce \textbf{AirInspect}, a diagnostic benchmark for embodied visual completion. AirInspect comprises 800 curated tasks across three simulated urban scenes organized along three difficulty dimensions: Starting Visibility ($V$), Evidence Clarity ($C$), and Semantic Reasoning ($R$). Each episode adheres to a unified \textbf{Landmark--Target--Evidence (L--T--E)} protocol, explicitly segregating navigation, viewpoint alignment, and evidence acquisition.
In addition, we propose a strong baseline named \textbf{ActUAV}, which constructs a hierarchical active-perception framework that decouples long-range semantic navigation from near-field viewpoint optimization. ActUAV synergizes lightweight semantic planning with event-triggered Vision--Language Intervention (VLI) for robust recovery and introduces continuous Spatial-Quality Gating (SG) for terminal refinement. Avoiding iterative VLM-based viewpoint scoring, ActUAV optimizes observation quality via deterministic geometric constraints, effectively bridging the reachability-completion gap.
Our contributions are summarized as follows:
\begin{itemize}
    \item We formalize the \emph{reachability-completion gap}, demonstrating that navigation success and embodied visual completion are distinct capabilities requiring separate evaluation in VLN.
    \item We introduce \textbf{AirInspect}, a diagnostic benchmark with an L--T--E protocol and a human-verified evidence library for assessing evidence acquisition beyond arrival.
    \item We present \textbf{ActUAV}, a hierarchical baseline that synergizes semantic planning with continuous viewpoint refinement, substantially outperforming tested baselines in simulation on embodied visual completion.
\end{itemize}

\section{Related Work}
\subsection{Embodied UAV Tasks}
Before language-conditioned aerial navigation, UAV benchmarks primarily focused on perception-centric tasks such as object detection, target tracking, and multimodal aerial perception~\cite{zhu2021detection,mueller2016benchmark,wang2025uavscenes}. VLN has evolved from discrete indoor environments~\cite{anderson2018vision,gu2022vision,park2023visual,wang2019reinforced} to continuous, open-world settings. Recent UAV-VLN advances enable instruction-guided navigation in continuous aerial environments~\cite{liu2023aerialvln,fan2023aerial,wang2025towards,wang2025airstar,zhang2025citynavagent,gao2025openfly,citynav2023}. Leveraging foundation models, contemporary systems improve grounding and reasoning via vision-language-action policies or modular LLM planning~\cite{zitkovich2023rt,ahn2022saycan,zhan2023navgpt,song2025towards,hu2025llvm,zhou2025open}. Language-conditioned visual grounding further enables semantic entities described in free-form text to be localized in visual observations~\cite{kamath2021mdetr}.
Nevertheless, prevailing benchmarks gauge success via destination proximity or field-of-view coverage~\cite{liu2023aerialvln,wang2025towards,xiao2025uav,gao2025openfly,guo2026huge,cai2026airnav}. Such navigation-centric protocols fail to verify post-arrival evidence acquisition, rendering failures from suboptimal viewpoints, occlusions, or insufficient resolution latent.
\subsection{Active Perception and Viewpoint Optimization}
Active perception enhances performance via deliberate viewpoint selection~\cite{bajcsy2018revisiting}. Representative paradigms include Next-Best-View (NBV) planning and visual servoing~\cite{chaumette2006visual,hutchinson1996tutorial,gans2007stable,falanga2017vision,keipour2022visual}. NBV optimizes observation quality, whereas servoing exploits image feedback for geometric alignment.
Although recent works integrate semantic reasoning with embodied navigation and action planning~\cite{ahn2022saycan,dorbala2023can,zhong2025topvnav,hu2025llvm}, they prioritize destination arrival over terminal viewpoint refinement for evidence reliability. Closely related efforts such as OpenEQA~\cite{majumdar2024openeqa} investigate active information gathering for embodied question answering. Building on these precedents, our work specifically targets aerial urban inspection via an L--T--E evaluation protocol and deterministic spatial-quality gating.
\section{Problem Formulation}
\label{sec:problem}
\subsection{From Reachability to Embodied Completion}
Conventional UAV-VLN benchmarks define success primarily in terms of target arrival~\cite{wang2025towards,zhang2025citynavagent}. In contrast, AirInspect requires both arrival and acquisition of task-valid visual evidence.
Given an instruction $\mathcal{I}$ and an observation history $\mathbf{o}_{\le t}$, the agent follows a policy $\pi(a_t\mid\mathcal{I},\mathbf{o}_{\le t})$ until the reachability criterion is satisfied:
\begin{equation}
\label{eq:reach}
\|\mathbf{p}_T-\mathbf{p}^{*}\|_2\le\epsilon_{\rm mac},
\end{equation}
where $\mathbf{p}_T$ and $\mathbf{p}^{*}$ denote the final UAV position and the ground-truth target position, respectively.
While Eq.~\eqref{eq:reach} gauges navigation success, embodied inspection necessitates reliable evidence acquisition via active viewpoint optimization~\cite{bajcsy2018revisiting,keipour2022visual}. Occlusion, target truncation, or suboptimal viewpoints can cause inspection failure despite successful arrival. We formalize this discrepancy as the \textbf{reachability-completion gap}.
AirInspect defines task completion as
\begin{equation}
\label{eq:completion}
\mathcal{S}=\mathcal{R}\land\mathcal{E},
\end{equation}
where $\mathcal{R}$ is navigation success and $\mathcal{E}$ indicates sufficient evidence for semantic verification.
\begin{figure*}[t]
\centering
\includegraphics[width=0.92\textwidth]{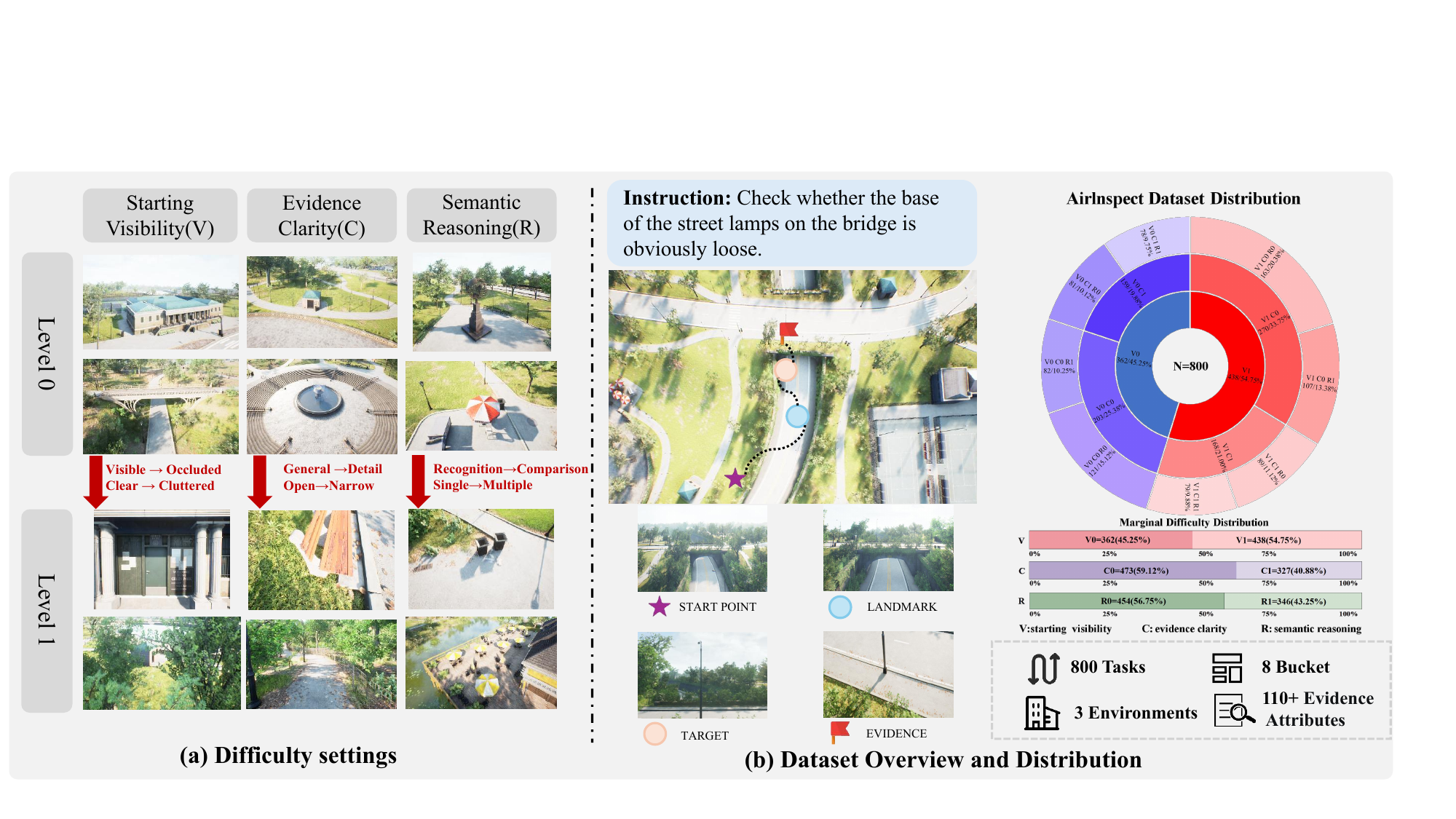}
\caption{Overview of the AirInspect benchmark, including difficulty settings, example episodes, and dataset statistics.}
\label{fig:dataset}
\end{figure*}
\section{The AirInspect Benchmark}
\label{sec:benchmark}
To study embodied UAV inspection beyond destination arrival, we introduce \textbf{AirInspect}, a benchmark built on the Landmark--Target--Evidence (L--T--E) paradigm. AirInspect comprises four complementary resources: (1) 800 inspection tasks across three urban scenes; (2) a standardized L--T--E protocol separating navigation, inspection, and evidence verification; (3) execution traces for behavioral analysis; and (4) a human--VLM-aligned evidence library for reliable evaluation. Table~\ref{tab:benchmark} compares AirInspect with representative embodied navigation benchmarks.
\subsection{Landmark--Target--Evidence Task Definition}
AirInspect adopts a three-stage \textbf{Landmark--Target--Evidence (L--T--E)} pipeline. The instruction $\mathcal{I}$ is decomposed into the triplet $\langle\mathcal{L},\mathcal{T},\mathcal{E}\rangle$:
\paragraph{Landmark ($\mathcal{L}$).} Anchor global navigation via a prominent semantic landmark.
\paragraph{Target ($\mathcal{T}$).} Traverse from the landmark to the target.
\paragraph{Evidence ($\mathcal{E}$).} Refine viewpoint until acquiring evidence.
The final evidence frame governs the evidence-validity assessment, enabling navigation success and embodied completion to be evaluated separately. This protocol underpins the AirInspect benchmark and the ActUAV framework.
\begin{table}[t]
\centering
\footnotesize
\setlength{\tabcolsep}{1.5pt}
\renewcommand{\arraystretch}{1.08}
\begin{tabular}{@{}lcccccc@{}}
\toprule
\textbf{Benchmark} &
\textbf{Open} &
\textbf{Sp.-Rel.} &
\textbf{Goal Prec.} &
\textbf{Evidence} &
\textbf{Task} \\
\midrule
R2R        & $\times$ & $\times$ & Room      & Goal  & VLN \\
REVERIE    & $\times$ & $\checkmark$ & Object    & Box   & RefNav \\
AerialVLN  & $\times$ & $\times$ & Building  & Goal  & VLN \\
OpenFly    & $\checkmark$ & $\times$ & Building  & Goal  & VLN \\
UAV-ON     & $\checkmark$ & $\times$ & Object    & FoV   & ObjNav \\
HUGE       & $\checkmark$ & $\times$ & Traj.     & Traj. & VLA \\
\midrule
\textbf{AirInspect}
& $\checkmark$
& $\checkmark$
& \textbf{Evidence}
& \textbf{H+V}
& \textbf{VLN + Insp.} \\
\bottomrule
\end{tabular}
\vspace{2pt}
\caption{
Comparison of embodied navigation benchmarks across open-vocabulary/open-world support (Open), spatial-relational reasoning (Sp.-Rel.), goal precision (Goal Prec.), evidence verification (Evidence), and task type (Task).
H+V: Human + VLM; Insp.: Inspection; Traj.: Trajectory; FoV: Field of View.
AirInspect explicitly evaluates embodied inspection beyond destination arrival.
}

\label{tab:benchmark}
\end{table}
\subsection{Task Difficulty Taxonomy}
\label{sec:benchmark_taxonomy}
AirInspect organizes tasks along three difficulty dimensions.
\paragraph{Starting Visibility ($V$).}
$V_0$ denotes directly visible targets, whereas $V_1$ requires landmark-guided exploration.
\paragraph{Evidence Clarity ($C$).}
$C_0$ requires coarse object recognition, while $C_1$ demands fine-grained evidence through viewpoint refinement.
\paragraph{Semantic Reasoning ($R$).}
$R_0$ can be solved by direct perception, whereas $R_1$ requires relational reasoning.
Their Cartesian product yields a $2\times2\times2$ taxonomy for diagnosing failures in navigation, evidence acquisition, and semantic reasoning.
\subsection{Multi-Scene Task Construction}
\label{sec:benchmark_pipeline}
Each task follows the L--T--E protocol and is represented by a semantic triplet $\langle\mathcal{L},\mathcal{T},\mathcal{E}\rangle$, together with its initial state, difficulty labels, and reference answer.
To balance difficulty, each episode is assigned an adaptive execution budget:
\begin{equation}
T_{\max}^{(i)}
=
\min\!\left(
180 + 30V_i + 60C_i + 30R_i,\,
300
\right).
\end{equation}
\subsection{Auxiliary Resources and Statistics}
AirInspect contains 800 tasks across three urban scenes, covering 40 landmarks, 99 target categories, and 112 evidence attributes, as shown in Fig.~\ref{fig:dataset}. Instructions average 12.36 words, and over 87\% of tasks require landmark grounding.
Beyond task annotations, AirInspect provides execution traces for analyzing agent behaviors and a human--VLM-aligned evidence library for evaluation.
\begin{figure*}[t]
\centering
\includegraphics[width=0.8\textwidth]{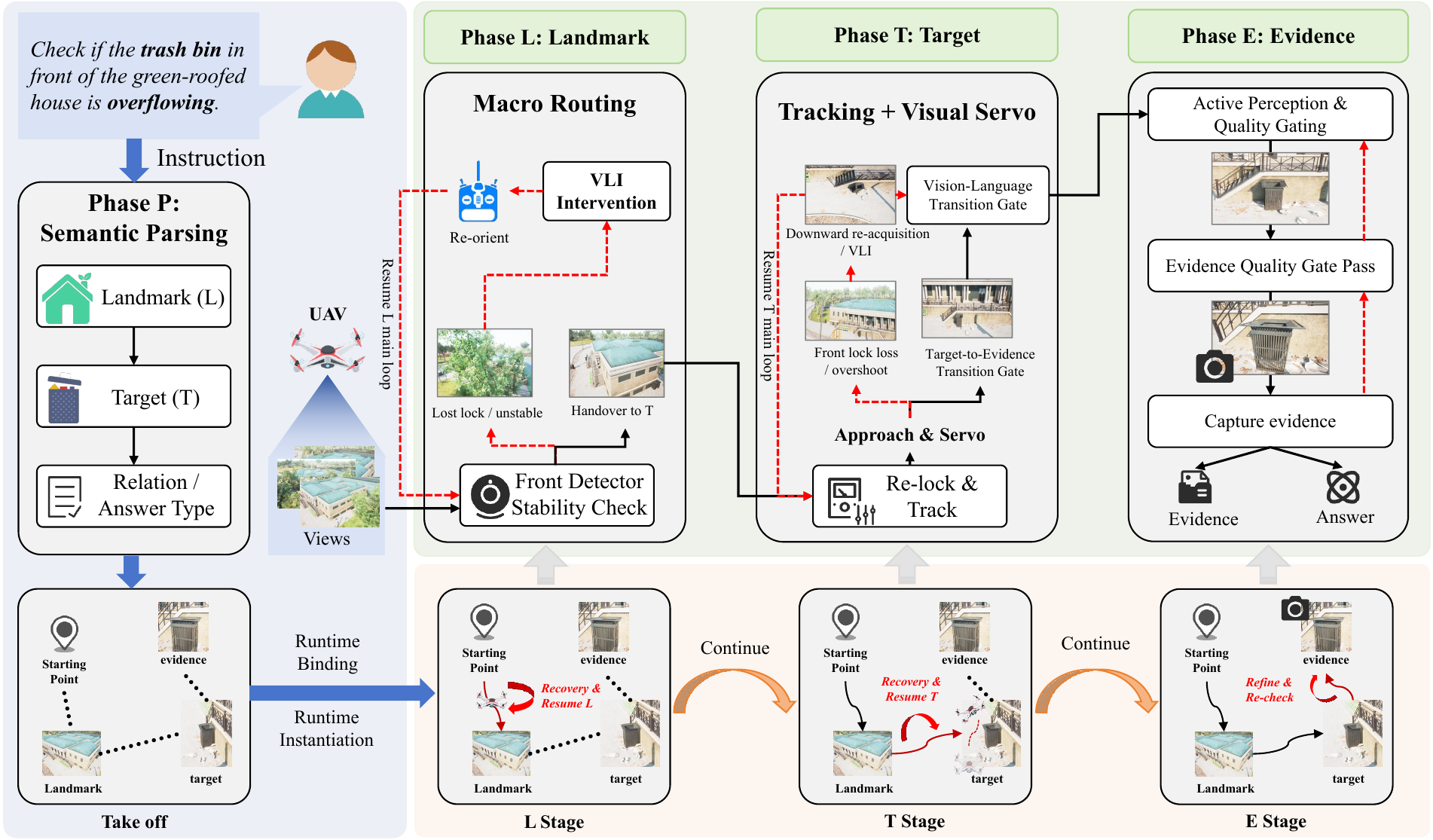}
\caption{\textbf{Overview of ActUAV.} Phase~P parses instructions into an L--T--E triplet; Phases~L--T combine high-frequency visual servoing with event-triggered VLM recovery; Phase~E performs Spatial-Quality Gating for terminal evidence acquisition.}
\label{fig:Method}
\end{figure*}
\begin{figure}[t]
\centering
\includegraphics[width=0.47\textwidth]{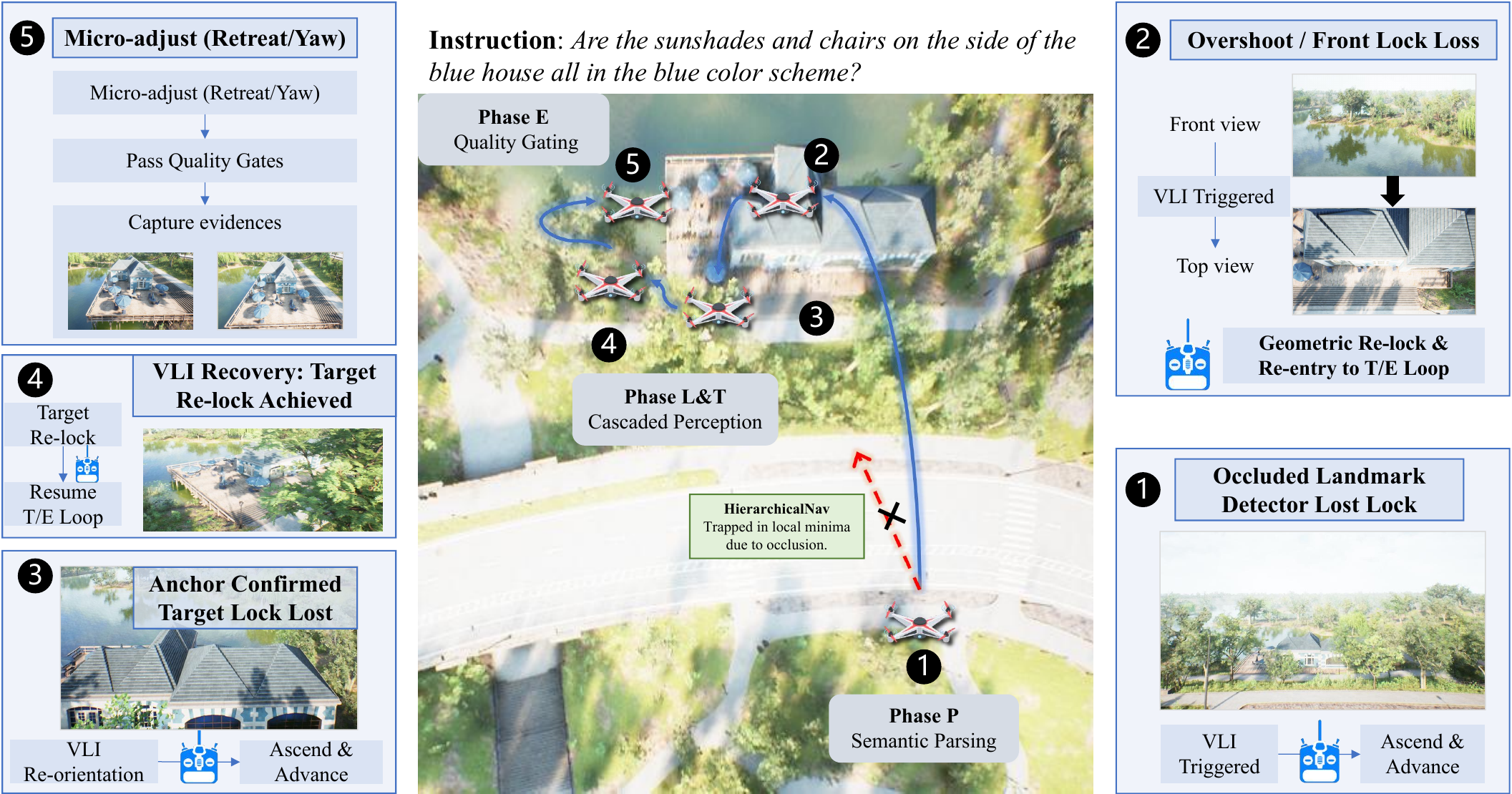}
\caption{ActUAV uses VLI to overcome occlusion and SG to secure evidence, while the baseline gets trapped locally.}
\label{fig:CaseStudy}
\end{figure}
\section{Method}
\subsection{Overview of the ActUAV Architecture}
\label{sec:overview}
ActUAV is a hierarchical embodied inspection framework and the underlying system provides vehicle state estimation, reactive motion primitives, waypoint execution, obstacle-aware flight control, and image-based visual servoing, whereas ActUAV contributes a lightweight semantic decision layer for embodied inspection.
Different from foundation-model-based embodied control approaches that couple vision, language, and action generation~\cite{zitkovich2023rt,hu2025llvm,uavflow2025}, ActUAV invokes vision-language models only when semantic reasoning is required, while continuous navigation and control remain geometric and lightweight. This separation keeps nominal flight control lightweight while avoiding redundant VLM inference.
As illustrated in Fig.~\ref{fig:Method}, ActUAV consists of three stages:
\paragraph{Semantic Anchoring (Phase~P).}
Parse the instruction into a Landmark--Target--Evidence (L--T--E) triplet to establish structured semantic objectives.
\paragraph{Event-Triggered Semantic Navigation (Phases~L--T).}
Combine reactive navigation and continuous visual tracking with Vision--Language Intervention (VLI), which is activated only when geometric perception becomes unreliable.
\paragraph{Spatial-Quality Gating (Phase~E).}
Refine the terminal viewpoint via bounded deterministic geometric rules prior to verification. An execution example is illustrated in Fig.~\ref{fig:CaseStudy}, demonstrating how semantic grounding, event-triggered recovery, and viewpoint refinement are coordinated.
\subsection{Semantic Anchoring (Phase~P)}
\label{sec:phase_p}
Inspection targets may be invisible from the initial viewpoint because of distance or occlusion~\cite{wang2025towards,xiao2025uav}. Rather than searching directly for the target, ActUAV first establishes a semantic landmark as an intermediate navigation objective.
Given an instruction $\mathcal{I}$, a lightweight LLM decomposes it into an L--T--E triplet
$\langle\mathcal{L},\mathcal{T},\mathcal{E}\rangle$,
where $\mathcal{L}$ denotes the landmark, $\mathcal{T}$ the inspection target, and $\mathcal{E}$ the required evidence. The landmark provides a stable semantic anchor for subsequent navigation, while fine-grained target localization and evidence acquisition are deferred until the UAV reaches the landmark vicinity.
\subsection{Event-Triggered Semantic Navigation (Phases~L--T)}
\label{sec:phase_lt}
Following semantic anchoring, ActUAV combines reactive navigation with event-triggered semantic reasoning.
\paragraph{Reactive Navigation.}
Instead of explicit global path planning, the UAV performs reactive exploration through yaw scanning and relative motion primitives to search for the instructed landmark. Once detected, the landmark position is estimated from open-vocabulary detection and depth cues, generating a geometric proxy with an appropriate standoff distance. The proxy is then executed through the underlying waypoint controller. The UAV pose is continuously obtained from the underlying autonomy stack, while lightweight LiDAR-based braking and collision monitoring provide reactive obstacle avoidance during flight.
\paragraph{Continuous Visual Tracking.}
Landmark and target perception are performed by a shared open-vocabulary detector (YOLO-World~\cite{cheng2024yolo}). Under nominal conditions, image-based visual servoing (IBVS)~\cite{chaumette2006visual,gans2007stable,keipour2022visual} continuously regulates forward motion, yaw, and altitude according to the target image geometry, maintaining stable tracking without invoking large foundation models.
\paragraph{Vision--Language Intervention (VLI).}
When geometric tracking fails persistently because of occlusion or target loss, ActUAV triggers a VLM during hovering (see Appendix for trigger and timing details) to infer a structured semantic recovery action (e.g., lateral translation or altitude adjustment). The suggested action is executed using the existing motion primitives, after which control immediately returns to the reactive navigation layer.
By combining the underlying geometric navigation stack with event-triggered semantic reasoning, ActUAV supports robust long-range navigation while avoiding continuous VLM inference during flight.
\subsection{Spatial-Quality Gating (Phase~E)}
\label{sec:phase_e}
Reaching the target vicinity does not guarantee successful inspection. Instead of terminating upon arrival, ActUAV performs bounded viewpoint refinement before evidence acquisition.
We introduce Spatial-Quality Gating (SG), a deterministic refinement mechanism built on the underlying visual-servo controller. Before capturing the terminal evidence frame, SG regulates the viewpoint through three rules:
\paragraph{Scale and Margin ($\mathcal{G}_{\mathrm{scale}}$).}
The UAV advances when the projected target area falls below 0.02 to ensure sufficient resolution, and retreats when the bounding box crosses a 5\% image-border margin to prevent truncation.
\paragraph{Horizontal Centering ($\mathcal{G}_{\mathrm{center}}$).}
The target is iteratively centered horizontally via yaw adjustment whenever its normalized horizontal offset exceeds 0.2.
\paragraph{Hover Stability ($\mathcal{G}_{\mathrm{stable}}$).}
Prior to capture, the UAV executes a hover-wait and a 1.5-s delay  to suppress motion blur and transient flight disturbances.
To break control limit cycles, SG introduces a small lateral perturbation when repeated actions are detected. The captured observation is then forwarded to the frozen VLM for semantic verification.

\section{Experiments}
\label{sec:experiments}
\begin{table*}[t]
\centering
\small
\setlength{\tabcolsep}{3.5pt}
\renewcommand{\arraystretch}{1.12}
\begin{tabular}{@{}lcccccccccccc@{}}
\toprule
\textbf{Method}
& \textbf{N-SR$\uparrow$}
& \textbf{T-SR$\uparrow$}
& \textbf{Align$\uparrow$}
& \textbf{CR$\downarrow$}
& \textbf{$V_0$$\uparrow$}
& \textbf{$V_1$$\uparrow$}
& \textbf{$C_0$$\uparrow$}
& \textbf{$C_1$$\uparrow$}
& \textbf{$R_0$$\uparrow$}
& \textbf{$R_1$$\uparrow$}
& \textbf{Time$\downarrow$} \\
\midrule
Coverage (HGC)
& 1.63 & 0.25 & 15.38 & 92.75
& 0.55 & 0.00
& 0.42 & 0.00
& 0.44 & 0.00
& 181.24 \\
Random Walk
& 3.13 & 0.50 & 16.00 & 79.25
& 0.83 & 0.23
& 0.63 & 0.31
& 0.44 & 0.58
& 162.56 \\
VLM-E2E
& 10.38 & 1.88 & 18.07 & 54.38
& 4.14 & 0.00
& 2.11 & 1.53
& 2.86 & 0.58
& 237.72 \\
YOLO-Nav
& 16.50 & 3.75 & 22.73 & 42.13
& 4.97 & 2.74
& 6.34 & 0.00
& 1.76 & 6.36
& 197.21 \\
HierarchicalNav
& 18.75 & 5.75 & 30.67 & 34.13
& 10.77 & 1.60
& 9.09 & 0.92
& 7.49 & 3.47
& 162.64 \\
Active-NBV
& 21.75 & 9.63 & 44.25 & 28.38
& 14.09 & 5.94
& 14.59 & 2.45
& 7.27 & 12.72
& 183.72 \\
\midrule
\textbf{ActUAV}
& \textbf{26.75}
& \textbf{20.88}
& \textbf{78.04}
& \textbf{2.50}
& \textbf{35.64}
& \textbf{8.68}
& \textbf{32.98}
& \textbf{3.36}
& \textbf{19.16}
& \textbf{23.12}
& \textbf{166.93} \\
\bottomrule
\end{tabular}
\vspace{3pt}
\caption{
Comparison on AirInspect.
$V_0/C_0/R_0$ and $V_1/C_1/R_1$ denote task success rates under the standard and challenging partitions of the three difficulty dimensions, respectively.
Higher is better except for collision rate (CR) and execution time.
}
\label{tab:main_results}
\end{table*}
\begin{table}[t]
\centering
\footnotesize
\setlength{\tabcolsep}{1.8pt}
\renewcommand{\arraystretch}{1.12}
\begin{tabular}{@{}lcccccc@{}}
\toprule
\textbf{Model} &
\textbf{Scale} &
\textbf{Latency$\downarrow$} &
\textbf{Evidence} &
\textbf{QA} &
\textbf{Loc.} &
\textbf{Action} \\
&
&
\textbf{(s)} &
\textbf{Acc.} &
\textbf{Acc.} &
\textbf{Acc.} &
\textbf{Acc.} \\
\midrule
GPT-5.6             & Large & 5.64 & 58.33 & \textbf{77.08} & 47.92 & 22.92 \\
Claude Sonnet 5     & Large & 4.04 & 47.92 & 70.83 & 35.42 & \textbf{58.33} \\
Gemini 3.5 Flash    & Small & 6.26 & \textbf{93.75} & \textbf{77.08} & 43.75 & 29.17 \\
GLM-4V-Plus         & Large & 5.91 & 79.17 & 47.92 & \textbf{70.83} & 16.67 \\
Qwen-VL-Max         & Large & 1.16 & 89.58 & 70.83 & 45.83 & 41.67 \\
Qwen-VL-Plus & Small & \textbf{0.95} & 75.00 & 60.42 & 26.67 & 28.33 \\
\bottomrule
\end{tabular}
\vspace{3pt}
\caption{
Zero-shot VLM evaluation on the Human--VLM Evidence Library. Latency is the average inference time per image. Accuracy (\%) is reported for evidence clarity (Evidence), QA sufficiency (QA), target localization (Loc.), and recovery action reasoning (Action).
}
\label{tab:oracle_validation}
\end{table}

\subsection{Evaluation Protocol}
\label{sec:exp_metrics}
AirInspect evaluates embodied inspection beyond mere arrival by disentangling navigation, evidence acquisition, and task completion.
\paragraph{Navigation Success Rate (N-SR).}
N-SR is the percentage of episodes in which the agent reaches the target vicinity ($\le20\text{ m}$) without collision and within execution budgets (see Appendix for episode stopping criteria). It measures navigation capability irrespective of inspection quality.
\paragraph{Alignment Rate (Align).}
Among episodes with successful navigation, Align is the percentage whose final observation satisfies the Oracle-verified evidence requirements. It measures the quality of terminal viewpoint alignment.
\paragraph{Task Success Rate (T-SR).}
Embodied completion requires both successful navigation and evidence acquisition:
\begin{equation}
\mathrm{T\!-\!SR} = \mathrm{N\!-\!SR} \times \mathrm{Align}.
\end{equation}
\paragraph{Auxiliary Metrics.}
Collision Rate (CR) quantifies episodes terminated by collision. Average execution time (Time) is reported over all completed episodes.
\subsection{Experimental Settings}
\label{sec:setup}
\paragraph{Baselines.}
We compare ActUAV with six representative paradigms covering distinct embodied navigation strategies: random exploration, coverage-based search~\cite{galceran2013survey}, end-to-end vision--language--action (VLA)~\cite{zitkovich2023rt}, reactive open-vocabulary navigation based on object detection~\cite{cheng2024yolo}, hierarchical LLM-guided navigation~\cite{ahn2022saycan,zhan2023navgpt}, active-perception navigation with NBV-style viewpoint selection~\cite{bajcsy2018revisiting}. Together, these baselines span exploration-, perception-, planning-, and foundation-model-driven embodied agents.
\paragraph{Implementation Details.}
All methods are evaluated under the zero-shot protocol on AirInspect using the same simulator, task initialization, execution budgets, and evaluation pipeline. ActUAV employs Qwen-Turbo for L--T--E instruction parsing, YOLO-World for open-vocabulary landmark and target detection, and Qwen-VL-Plus~\cite{bai2023qwenvl} for both event-triggered semantic recovery and terminal evidence verification in the main evaluation pipeline, where model outputs are matched against ground-truth references to compute T-SR. Qwen-VL-Max (also from the Qwen-VL family~\cite{bai2023qwenvl}) is evaluated only in the supplementary Human--VLM Evidence Analysis rather than the main pipeline. While all methods share the AirSim simulator, flight state estimation, and low-level waypoint execution interfaces, reactive obstacle handling and terminal viewpoint control differ across baselines.

\subsection{Human--VLM Evidence Analysis}
\label{sec:vlm_analysis}
To assess the capability of current VLMs in embodied inspection, we evaluate representative models on the Human--VLM Evidence Library, an independent set of 96 human-verified evidence images collected from tasks spanning different difficulty groups. Two experts annotated each sample independently and resolved disagreements through discussion. Table~\ref{tab:oracle_validation} reports image-level, field-wise exact-match accuracy across four embodied-inspection capabilities; these scores reflect image-level alignment rather than a task-level oracle audit, and no single model consistently excels across all dimensions.
This observation motivates the design of ActUAV. Rather than relying on continuous end-to-end VLM control, ActUAV invokes VLM reasoning during flight only when semantic intervention is required, while geometric perception and control remain responsible for real-time navigation and viewpoint refinement.

\subsection{Quantitative Comparison}
\label{sec:main_results}
Table~\ref{tab:main_results} reports zero-shot performance on AirInspect. Besides overall performance, we separately evaluate each method on the easy ($V_0,C_0,R_0$) and challenging ($V_1,C_1,R_1$) partitions to analyze robustness under different inspection conditions.
\paragraph{Bridging the reachability-completion gap.}
Although several baselines achieve reasonable Navigation Success Rates, their Alignment remains consistently low, leading to poor Task Success Rates. This gap confirms that reaching the target vicinity alone rarely guarantees valid inspection evidence. By combining semantic anchoring, event-triggered recovery, and viewpoint-quality regulation, ActUAV substantially improves Alignment and consequently achieves the highest T-SR.
\begin{table}[t]
\centering
\small
\setlength{\tabcolsep}{4pt}
\renewcommand{\arraystretch}{1.1}
\begin{tabular}{lcccccc}
\toprule
\multirow{2}{*}{\textbf{Variant}}
& \multicolumn{3}{c}{\textbf{Components}}
& \multicolumn{3}{c}{\textbf{Metrics}} \\
\cmidrule(lr){2-4}\cmidrule(lr){5-7}
& \textbf{SA} & \textbf{VLI} & \textbf{SG}
& \textbf{N-SR} & \textbf{T-SR} & \textbf{Align} \\
\midrule
w/o SA  & $\times$ & $\checkmark$ & $\checkmark$ & 9.25 & 3.63 & 39.24 \\
w/o VLI & $\checkmark$ & $\times$ & $\checkmark$ & 7.75 & 2.38 & 30.71 \\
w/o SG  & $\checkmark$ & $\checkmark$ & $\times$ & 9.88 & 5.88 & 59.51 \\
\midrule
\textbf{ActUAV}
& $\checkmark$ & $\checkmark$ & $\checkmark$
& \textbf{26.75}
& \textbf{20.88}
& \textbf{78.04} \\
\bottomrule
\end{tabular}
\vspace{3pt}
\caption{Ablation results. SA: Semantic Anchoring; VLI: Vision--Language Intervention; SG: Spatial-Quality Gating.}
\label{tab:ablation}
\end{table}
\paragraph{Performance across Difficulty Levels.}
Performance drops sharply from $V_0/C_0$ to $V_1/C_1$, highlighting the challenge of target invisibility and fine-grained inspection. Conversely, $R_1$ exceeds $R_0$ (e.g., 23.12\% vs. 19.16\% for ActUAV), as relational references can provide spatial cues for localization and $R_0/R_1$ are marginal splits with differing $V/C$ distributions. Although ActUAV outperforms all tested baselines across partitions, its margin on $C_1$ is modest (3.36\% vs. 2.45\%), confirming that fine-grained inspection remains challenging.
\paragraph{Safety and Efficiency.}
Despite introducing an additional evidence-acquisition stage, ActUAV records the lowest collision rate while maintaining execution time comparable to existing active-perception methods. This suggests that evidence-oriented inspection can be integrated into UAV autonomy stacks without sacrificing operational efficiency.
\begin{figure}[t]
\centering
\includegraphics[width=0.48\textwidth]{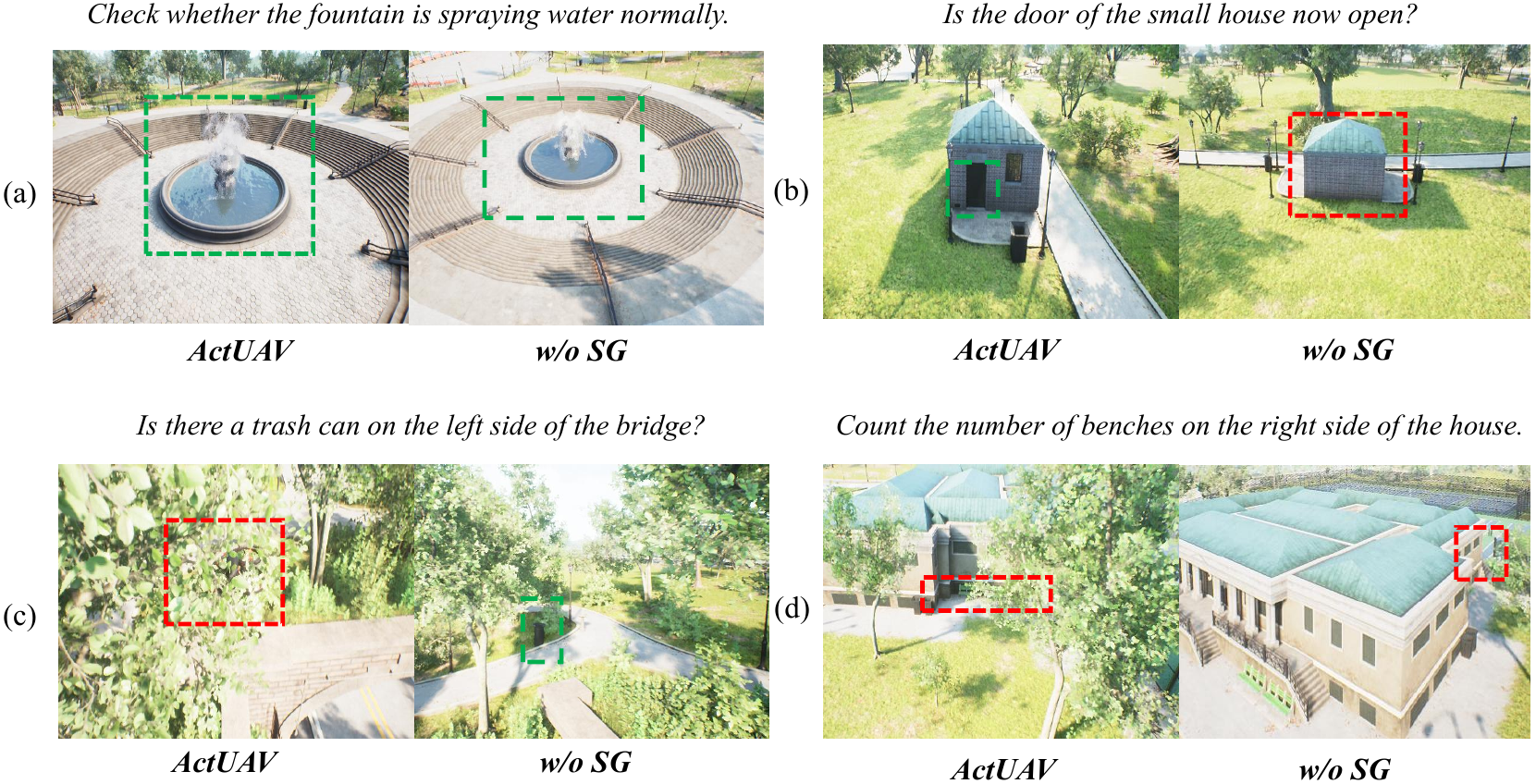}
\caption{ActUAV with or without SG. (a) Both succeed. (b) SG avoids premature stopping. (c) Refinement may cause grazing. (d) Both fail under occlusion.}
\label{fig:Ablation}
\end{figure}
\begin{figure}[t]
\centering
\includegraphics[width=0.48\textwidth]{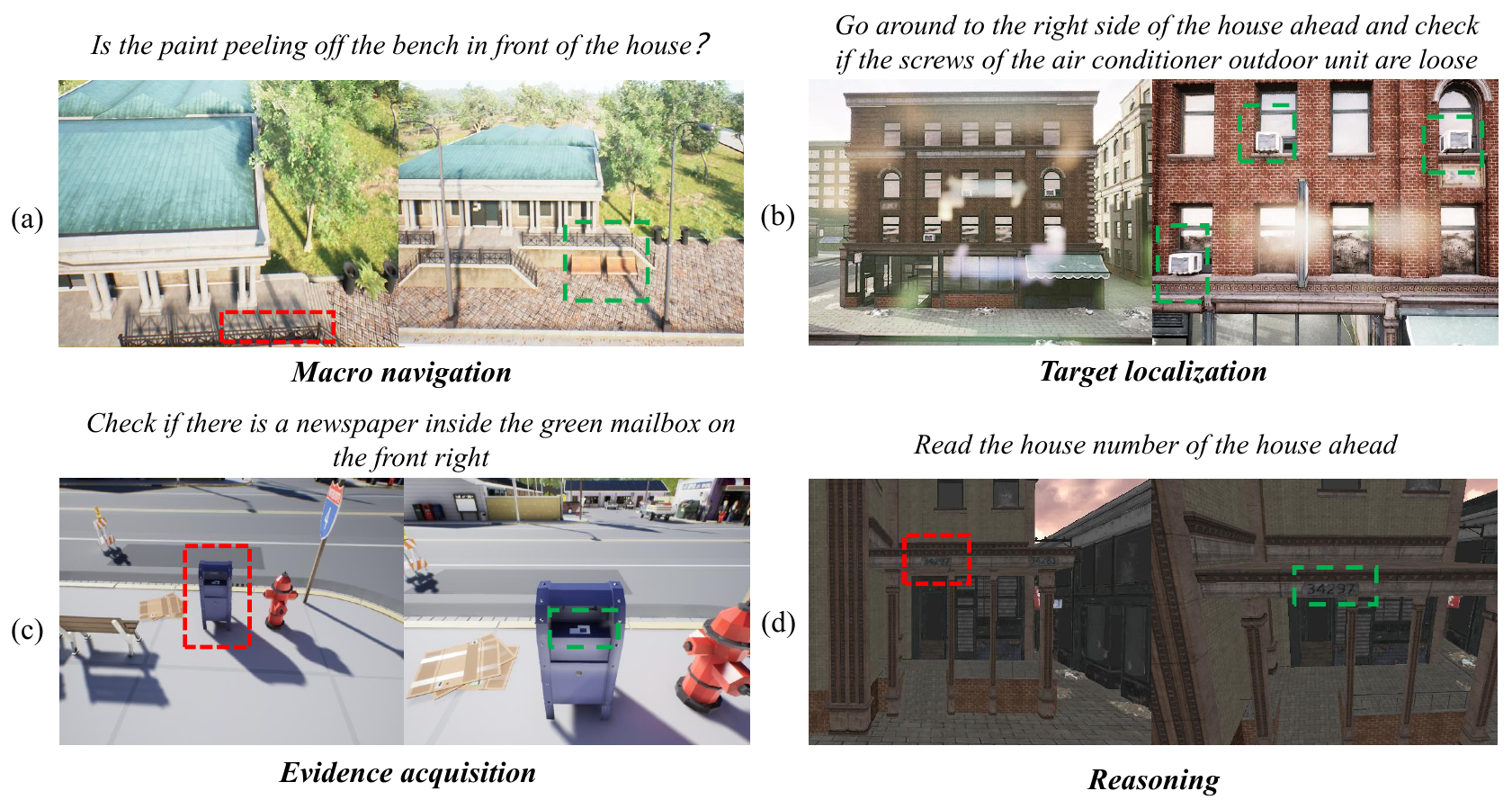}
\caption{Representative ActUAV failures. (a) VLI error. (b) Target loss. (c) SG timeout. (d) VLM reasoning error.}
\label{fig:FailureModes}
\end{figure}
\subsection{Ablation Study}
\label{sec:ablation}
Table~\ref{tab:ablation} quantifies the contribution of Semantic Anchoring (SA), Vision--Language Intervention (VLI), and Spatial-Quality Gating (SG).
Ablating SA substantially degrades N-SR, confirming that landmark-guided decomposition provides an effective semantic anchor for long-range exploration. Disabling VLI causes the largest drop in N-SR, highlighting the importance of event-triggered semantic recovery under geometric tracking failures. Removing SG also degrades overall performance, with particularly pronounced reductions in Alignment and T-SR, demonstrating the importance of terminal viewpoint refinement for embodied inspection. Notably, although SG operates in Phase~E, removing it also lowers N-SR (from 26.75\% to 9.88\%) because its closed-loop refinement governs near-field stopping and prevents overshoot or timeout, reflecting system-level coupling rather than a macro-navigation gain.
Collectively, the three modules complement distinct stages of the AirInspect pipeline: semantic grounding, robust navigation, and evidence-oriented completion.
\subsection{Failure Analysis}
\label{sec:failure}
We further analyze both the effectiveness and remaining limitations of ActUAV from two complementary perspectives. Figure~\ref{fig:Ablation} compares ActUAV with the \emph{w/o SG} variant, illustrating the role of Spatial-Quality Gating during terminal evidence acquisition. Figure~\ref{fig:FailureModes} summarizes the failure modes of the complete system.
\paragraph{Effectiveness of Spatial-Quality Gating.}
As shown in Fig.~\ref{fig:Ablation}, SG improves evidence quality by refining the terminal viewpoint before inspection. It is particularly beneficial when the initial observation is distant or poorly centered, enabling successful evidence acquisition after navigation. Nevertheless, SG is not universally beneficial. Under extremely cluttered environments, additional refinement may introduce collision risks, while severe occlusions remain challenging for both variants, indicating that geometric refinement alone cannot resolve all perception failures.
\paragraph{Failure Distribution.}
Figure~\ref{fig:FailureModes} categorizes failed episodes according to the L--T--E execution stage. Macro navigation and evidence acquisition account for the majority of failures (38.9\% and 34.9\%), followed by target localization (20.1\%) and semantic reasoning (6.1\%). This distribution suggests that embodied inspection is still limited by navigation and evidence acquisition rather than final VLM reasoning.
Representative examples further reveal four failure modes: inappropriate VLI recovery causing target loss, missed detections under challenging visual conditions, unsuccessful evidence acquisition despite reaching the target, and occasional reasoning failures after observations have been obtained. These results indicate that future improvements should prioritize more robust navigation and active evidence acquisition before enhancing semantic reasoning.
\subsection{Discussion}
\label{sec:qualitative}
\paragraph{Limitations.}
ActUAV relies on heuristic geometric thresholds for viewpoint refinement. While effective in evaluated scenarios, these fixed criteria may require recalibration across substantially different scene scales or sensing conditions. Moreover, the recovery pipeline depends on both open-vocabulary perception and event-triggered VLM reasoning, which may become unreliable under severe occlusion or perceptually ambiguous observations. Finally, our evaluation is currently restricted to three simulated urban scenes without unseen-scene transfer or real-world flight validation, and fine-grained inspection ($C_1$, 3.36\%) remains largely unsolved.
\paragraph{Future Directions.}
Future work will explore learned adaptive viewpoint optimization to replace fixed geometric thresholds, as well as persistent embodied memory and long-horizon planning for large-scale inspection.

\section{Conclusion}
\label{sec:conclusion}
This paper identifies the \emph{reachability-completion gap} in simulated urban UAV vision-language navigation, where reaching a target does not guarantee valid visual evidence. To evaluate this gap systematically, we introduce \textbf{AirInspect}, an embodied inspection benchmark built on the Landmark--Target--Evidence (L--T--E) protocol that decouples navigation success from evidence-grounded completion.
We further present \textbf{ActUAV}, a hierarchical active-perception baseline integrating semantic anchoring, event-triggered semantic recovery, and Spatial-Quality Gating. Experiments demonstrate consistent gains over tested baselines in simulation, while revealing that macro navigation remains the dominant failure mode and post-arrival evidence acquisition—especially for fine-grained targets—remains a critical challenge. We hope AirInspect and ActUAV support future research on evidence-oriented UAV inspection.
\bibliography{aaai2026}
\end{document}